\documentclass[10pt,letterpaper]{article}

\usepackage[T1]{fontenc}
\usepackage[utf8]{inputenc}
\usepackage{mathpazo}
\usepackage[scaled=0.90]{helvet}
\usepackage{inconsolata}
\usepackage[margin=0.88in,top=0.82in,bottom=0.90in,headheight=19pt]{geometry}
\usepackage{microtype}
\usepackage{setspace}
\usepackage{amsmath,amssymb,amsfonts}
\usepackage{booktabs}
\usepackage{array}
\usepackage{graphicx}
\usepackage{xcolor}
\usepackage{tikz}
\usetikzlibrary{arrows.meta,positioning,shapes.geometric,fit,backgrounds,calc}
\usepackage{algorithm}
\usepackage{algpseudocode}
\usepackage{enumitem}
\usepackage{caption}
\usepackage{fancyhdr}
\usepackage{titlesec}
\usepackage[numbers,sort&compress]{natbib}
\usepackage{xurl}
\usepackage{hyperref}
\definecolor{AccentEmerald}{HTML}{047857}
\definecolor{AccentTeal}{HTML}{0D9488}
\definecolor{AccentSlate}{HTML}{1E293B}
\definecolor{AccentMuted}{HTML}{475569}
\definecolor{SoftMint}{HTML}{ECFDF5}
\definecolor{SoftSlate}{HTML}{F8FAFC}
\definecolor{SoftAmber}{HTML}{FFFBEB}
\definecolor{SoftBlue}{HTML}{EFF6FF}
\definecolor{SoftRed}{HTML}{FEF2F2}
\definecolor{RuleGray}{HTML}{CBD5E1}

\hypersetup{
  colorlinks=true,
  linkcolor=AccentEmerald,
  citecolor=AccentEmerald,
  urlcolor=AccentEmerald,
  pdftitle={Loop-Aware Compression for Looped Mixture-of-Experts: Pass-Stratified Expert Pruning and L2-Anchored Differentiable GGUF Block-Scale Distillation},
  pdfauthor={Muhammad Saim},
  pdfsubject={Looped Mixture-of-Experts Compression, Expert Pruning, Mixed-Precision GGUF Quantization, Differentiable Block-Scale Distillation, Consumer 12 GB VRAM Inference},
  pdfkeywords={Mixture-of-Experts, Looped Transformers, Expert Pruning, REAP, LA-REAP, LA-Quant, GGUF, Quantization, Differentiable Block-Scale Distillation, Speculative Decoding, Inkling 2 Mini, Consumer GPU Inference}
}

\titleformat{\section}
  {\large\sffamily\bfseries\color{AccentSlate}}
  {\thesection}{0.6em}{}[\vspace{-0.35em}\textcolor{RuleGray}{\rule{\linewidth}{0.6pt}}]
\titleformat{\subsection}
  {\normalsize\sffamily\bfseries\color{AccentSlate}}
  {\thesubsection}{0.55em}{}
\titleformat{\subsubsection}
  {\small\sffamily\bfseries\color{AccentMuted}}
  {\thesubsubsection}{0.5em}{}

\renewcommand{\headrulewidth}{0.4pt}
\renewcommand{\headrule}{\hbox to\headwidth{\color{RuleGray}\leaders\hrule height \headrulewidth\hfill}}

\newcommand{\lareap}{\textsc{LA-REAP}}
\newcommand{\laquant}{\textsc{LA-Quant}}
\newcommand{\reap}{\textsc{REAP}}
\newcommand{\kl}{D_{\mathrm{KL}}}
\newcommand{\R}{\mathbb{R}}

\begin{document}
\thispagestyle{empty}

\noindent\textcolor{AccentEmerald}{\rule{\linewidth}{2.2pt}}
\vspace{0.12em}

\begin{center}
  {\LARGE\sffamily\bfseries\color{AccentSlate}
    Loop-Aware Compression for Looped Mixture-of-Experts:\\[0.18em]
    Pass-Stratified Expert Pruning and L\textsubscript{2}-Anchored Differentiable\\[0.18em]
    GGUF Block-Scale Distillation\par}
  \vspace{0.52em}

  {\large\bfseries\color{AccentSlate} Muhammad Saim}\\[0.22em]
  {\small\color{AccentSlate} National University of Computer and Emerging Sciences}\\[0.18em]
  {\small\color{AccentMuted}
    \href{mailto:k230708@nu.edu.pk}{\texttt{k230708@nu.edu.pk}} \quad$\cdot$\quad
    \href{https://orcid.org/0009-0002-0077-6012}{ORCID 0009-0002-0077-6012} \quad$\cdot$\quad
    \href{https://doi.org/10.5281/zenodo.25058774}{Earlier version \texttt{10.5281/zenodo.25058774}}}\\[0.35em]
  {\small\sffamily \textbf{Code \& artifacts}\quad
    \href{https://github.com/saim-x/inkling-prune}{github.com/saim-x/inkling-prune}\quad$\cdot$\quad
    \href{https://huggingface.co/saimcodes}{huggingface.co/saimcodes}}
\end{center}

\begin{abstract}
\noindent
In a looped mixture-of-experts language model, one set of weights must serve several passes through the same layers. We study how this constraint affects expert pruning and low-bit quantization in Inkling-2-Mini, a 26.4-billion-parameter multimodal model. At the exit of its shared core, the first and third passes share nine of their 32 highest-ranked experts, compared with 29 at an interior layer. We evaluate two ways to reduce memory use. LA-REAP combines pass-specific rankings with a quota for visual inputs. At 64 of 128 experts per layer, the tuned model reduces mean forward KL divergence from 0.5793 to 0.5193 relative to pooled contribution mass on the validation set used for selection. The gain comes from six synthetic interface prompts. On WikiText-2, divergence increases slightly from 0.3918 to 0.3954. LA-Quant retains all experts, assigns precision using measured sensitivity, and distills quantization scales with a penalty for departing from their initial values. Its 7.74 GB checkpoint passes 140 of 164 HumanEval problems, compared with 146 for an eight-bit reference. On a 200-item HellaSwag subset it scores 50.5\%, compared with 66.5\% for the same reference. On an RTX 3060, speculative decoding raises the mean decode rate across four prompts from 49.6 to 61.8 tokens per second. These results show how the choice of evaluation domain affects the apparent benefit of compression.
\end{abstract}

\section{Introduction}
\label{sec:intro}

A sparse mixture-of-experts (MoE) language model activates a small subset of its parameters for each token~\citep{shazeer2017outrageously,fedus2022switch}. A looped transformer applies the same parameters repeatedly at different depths~\citep{dehghani2019universal,giannou2023looped,saunshi2025reasoning}. Combining these designs creates a problem for compression. An expert that contributes little on the first pass can matter on the last, yet pruning it removes it from every pass. Quantizing a shared tensor likewise changes every visit to that layer.

We study this problem in \texttt{Inkling-2-Mini}~\citep{thinkingmachines2026inkling2,inklingtraining}. Its 3,072 routed experts account for about 24.46 billion of its 26.4 billion parameters. At four bits each, the expert weights alone occupy 12.23\,GB of the 12.88\,GB available on a 12\,GiB GPU. Scales, other weights and inference state compete for the remaining memory~\citep{harris2026jjh}.

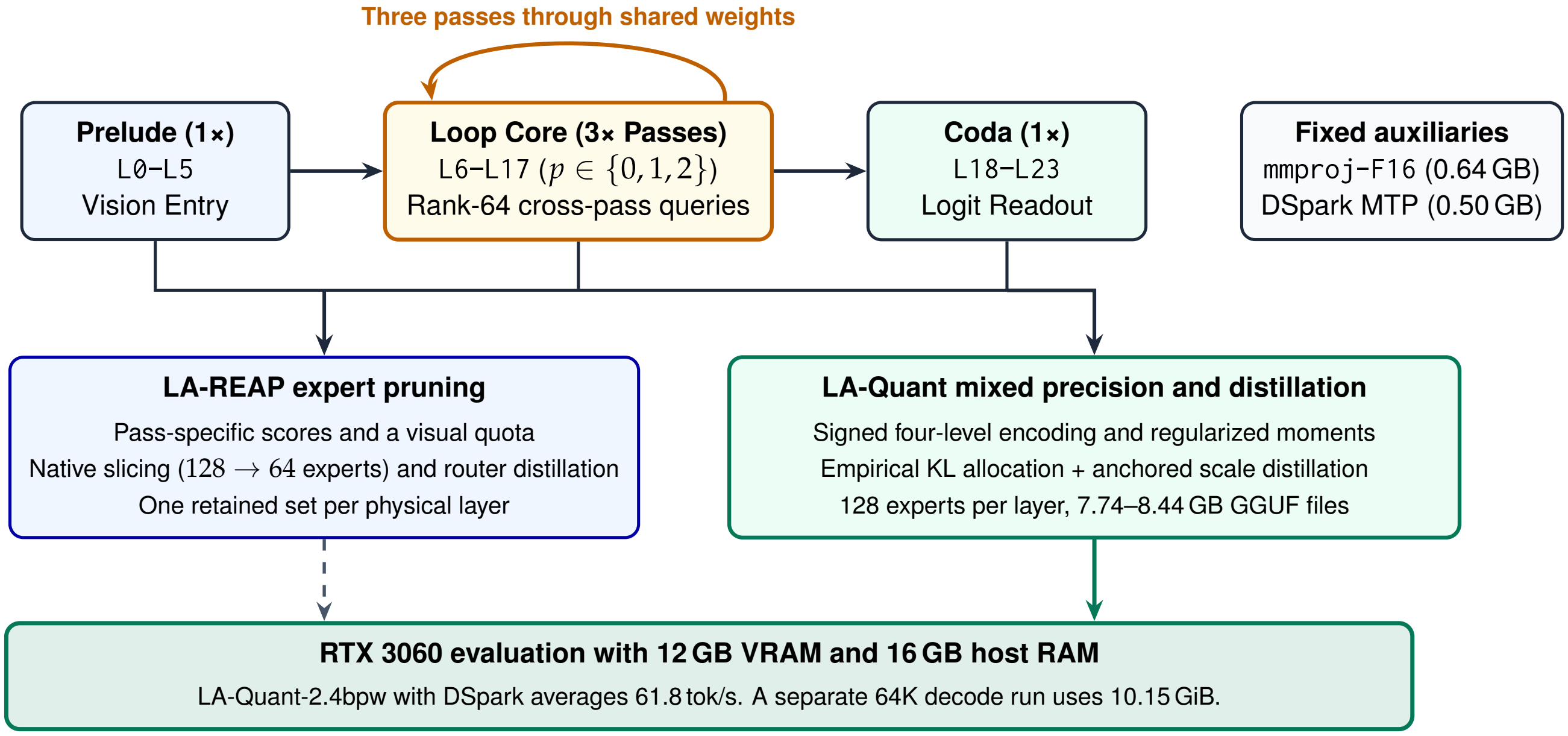
\begin{figure}[tbp]
\centering
\resizebox{\linewidth}{!}{%
\begin{tikzpicture}[
  font=\sffamily\footnotesize,
  box/.style={draw=AccentSlate, rounded corners=3.5pt, line width=0.8pt, align=center, inner sep=5pt, minimum height=1.05cm},
  stage/.style={box, fill=SoftSlate},
  loopbox/.style={box, fill=SoftAmber, draw=orange!75!black, line width=1.0pt},
  method1/.style={box, fill=SoftBlue, draw=blue!65!black},
  method2/.style={box, fill=SoftMint, draw=AccentEmerald, line width=1.0pt},
  hwbox/.style={box, fill=AccentEmerald!12, draw=AccentEmerald, line width=1.1pt},
  arr/.style={-{Stealth[length=5.5pt,width=4.5pt]}, line width=0.95pt, color=AccentSlate},
  darr/.style={-{Stealth[length=5pt,width=4pt]}, line width=0.85pt, dashed, color=AccentMuted}
]
  \node[stage, fill=SoftBlue, minimum width=2.45cm] (pre) {\textbf{Prelude (1\texttimes{})}\\\texttt{L0--L5}\\Vision Entry};
  \node[loopbox, right=0.85cm of pre, minimum width=3.55cm] (core) {\textbf{Loop Core (3\texttimes{} Passes)}\\\texttt{L6--L17} ($p\in\{0,1,2\}$)\\Rank-64 cross-pass queries};
  \node[stage, fill=SoftMint, right=0.85cm of core, minimum width=2.55cm] (coda) {\textbf{Coda (1\texttimes{})}\\\texttt{L18--L23}\\Logit Readout};
  \node[stage, right=0.85cm of coda, minimum width=2.65cm] (aux) {\textbf{Fixed auxiliaries}\\\texttt{mmproj-F16} (0.64\,GB)\\DSpark MTP (0.50\,GB)};

  \draw[arr] (pre) -- (core);
  \draw[arr] (core) -- (coda);

  \draw[arr, color=orange!75!black, line width=1.05pt]
    ($(core.north east)+(-0.45,0)$) .. controls +(0.1,0.68) and +(-0.1,0.68) ..
    node[above, font=\sffamily\scriptsize\bfseries, color=orange!75!black] {Three passes through shared weights}
    ($(core.north west)+(0.45,0)$);

  \node[method1, below=1.05cm of pre, xshift=1.55cm, minimum width=5.6cm, minimum height=1.6cm] (m1) {%
    \textbf{LA-REAP expert pruning}\\[2pt]
    \scriptsize Pass-specific scores and a visual quota\\
    \scriptsize Native slicing ($128\to64$ experts) and router distillation\\
    \scriptsize One retained set per physical layer
  };

  \node[method2, right=0.8cm of m1, minimum width=6.7cm, minimum height=1.6cm] (m2) {%
    \textbf{LA-Quant mixed precision and distillation}\\[2pt]
    \scriptsize Signed four-level encoding and regularized moments\\
    \scriptsize Empirical KL allocation + anchored scale distillation\\
    \scriptsize 128 experts per layer, 7.74--8.44\,GB GGUF files
  };

  \draw[AccentSlate,line width=.8pt] (pre.south) -- ++(0,-.45) -| (coda.south);
  \draw[AccentSlate,line width=.8pt] (core.south) -- ++(0,-.45);
  \draw[arr] (m1.north |- pre.south) ++(0,-.45) -- (m1.north);
  \draw[arr] ($(coda.south)+(0,-.45)$) -| (m2.north);

  \node[hwbox, below=0.75cm of $(m1.south)!0.5!(m2.south)$, minimum width=12.9cm, minimum height=0.95cm] (hw) {%
    \textbf{RTX 3060 evaluation with 12\,GB VRAM and 16\,GB host RAM}\\[1.5pt]
    \scriptsize LA-Quant-2.4bpw with DSpark averages 61.8\,tok/s. A separate 64K decode run uses 10.15\,GiB.
  };

  \draw[darr] (m1.south) -- (m1.south |- hw.north);
  \draw[arr, color=AccentEmerald, line width=1.1pt] (m2.south) -- (m2.south |- hw.north);
\end{tikzpicture}%
}
\caption{\textbf{Compression strategies for a shared core.} Each token traverses 48 logical layers. \lareap{} selects one expert subset per physical layer using statistics from all passes. \laquant{} assigns one format per expert tensor and updates scale parameters with the packed codes fixed.}
\label{fig:overview}
\end{figure}

Figure~\ref{fig:overview} shows the two approaches. We ask which expert rankings change across passes, whether a single retained subset can preserve the teacher's output distribution, and how an all-expert alternative performs at a similar file size. We use GGUF, the model file format supported by \texttt{llama.cpp}, and compare against public releases from Unsloth and Ora~\citep{gerganov2024llamacpp,unsloth2026inkling2gguf,ora2026inkling2}.

\begin{enumerate}[leftmargin=1.5em,itemsep=1pt,topsep=3pt,parsep=1pt]
  \item We measure agreement between expert rankings at each shared layer. At the loop exit the first and third passes overlap much less than in the interior (\S\ref{sec:discovery}).
  \item We extend router-weighted expert activation pruning (\reap{})~\citep{lasby2026reap} to aggregate scores across passes. We decompose validation error by input type to identify where the method helps (\S\ref{sec:lareap}).
  \item We choose one format per tensor using perturbations propagated through the loop. We then update block scales with an $L_2$ penalty while keeping the discrete codes fixed (\S\ref{sec:laquant}).
  \item We measure task scores and GPU performance at similar file sizes (\S\ref{sec:eval}).

\end{enumerate}

\section{Architecture and cross-pass measurements}
\label{sec:discovery}

\subsection{Structure of \texttt{Inkling-2-Mini}}
\label{sec:arch}

The 24 physical transformer blocks comprise a six-layer Prelude (\texttt{L0--L5}), a twelve-layer shared core (\texttt{L6--L17}) and a six-layer Coda (\texttt{L18--L23}). Visual patch embeddings enter the text stream in the Prelude. Three passes through the core give $6+3\cdot12+6=48$ logical layer visits per token. Rank-64 cross-pass queries connect the iterations. The upstream training procedure already reduced the number of experts per layer from 384 to 128~\citep{inklingtraining}.

Each layer routes a token to eight of 128 SwiGLU experts. With hidden width $H=2304$ and intermediate width $I=1152$, each expert has $3HI$ weights. The released expert weights use NVFP4 in \texttt{L0--L19} and MXFP8 in \texttt{L20--L23}. Throughout, BF16 refers to the evaluation representation of the released weights. It cannot recover precision lost earlier. We leave the vision projector and the optional three-layer \textsc{DSpark} drafter unchanged.

The down projection has contiguous row width $1152=18\cdot64=36\cdot32$. Because 256 does not divide this width, the standard row layout rules out 256-element formats such as \texttt{IQ2\_XS} for this projection. We consider \texttt{Q2\_0} and \texttt{NVFP4} for these rows. Gate/up rows have width 2304 and admit 256-element formats.

\subsection{How expert rankings change across passes}
\label{sec:pass_spec}

We profile 240 sequences spanning web and STEM text (84), code (60), mathematics (48), tool calls (24) and rendered interfaces (24). The recorded sample contains 118,391 tokens, including 3,456 visual patches. A forward hook indexes repeated calls to each core layer modulo three. We rank experts by the normalized hybrid score in Eq.~\eqref{eq:hybrid}, computed separately for each pass. Cosine similarity measures agreement between complete score vectors. For top-32 sets $U,V$, we also report $J=|U\cap V|/|U\cup V|$.

\begin{figure}[tbp]
  \centering
  \includegraphics[width=\linewidth]{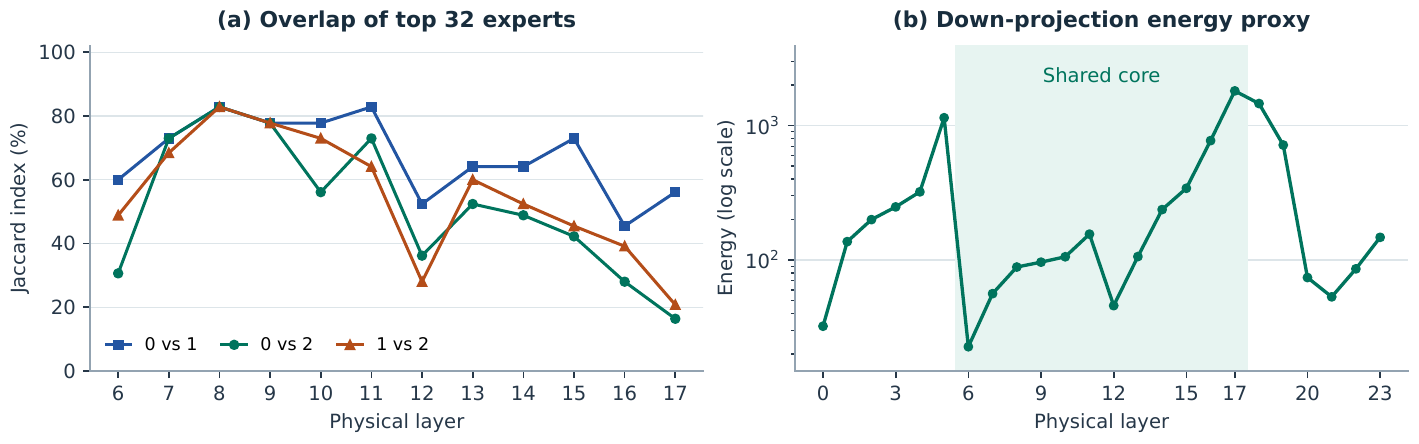}
  \caption{\textbf{Measurements across physical layers.} (a) Pairwise overlap of the top 32 experts in the shared core. (b) The energy proxy pools all passes at each layer. The shaded region marks the core. Differences between layers need not reflect changes from one pass to the next.}

  \label{fig:discovery}
\end{figure}

Figure~\ref{fig:discovery}a shows that agreement varies substantially with location. Passes 0 and 2 share 15 experts at \texttt{L6} ($J=0.306$), 29 at \texttt{L8} ($J=0.829$) and 14 at \texttt{L16} ($J=0.280$). At \texttt{L17} they share nine, giving $J=9/55=0.164$ and cosine similarity 0.431. Two independent uniform 32-subsets of 128 experts would share eight in expectation. This comparison gives a scale for the overlap, without assuming uniform routing. At \texttt{L12}, passes 1 and 2 have high cosine similarity (0.957) despite low top-set overlap ($J=0.280$). A cutoff can amplify small rank changes. The rankings alone establish neither semantic specialization nor the loss from pruning at a different cutoff.

\subsection{Layer energy and channel outliers}
\label{sec:energy}

We approximate down-projection output energy across $E=128$ experts by
\[
 E_L=\frac1E\sum_{e=0}^{E-1}\sum_{i,c} W_{L,e,i,c}^2 H_{L,e,c}.
\]
Here $W_{L,e,i,c}$ is the dequantized \texttt{ffn\_down} weight mapping input channel $c$ to output $i$ in expert $e$ at physical layer $L$. The importance matrix (imatrix) stores sums of squared input activations $S_{L,e,c}$ and routed token counts $N_{L,e}$. We use $H_{L,e,c}=S_{L,e,c}/\max(N_{L,e},1)$. The statistic omits cross-channel covariances and weights each expert equally (Figure~\ref{fig:discovery}b).
The proxy rises from 22.7 at \texttt{L6} to 155.7 at \texttt{L11}, falls to 45.8 at \texttt{L12}, then reaches 1805.2 at \texttt{L17}. The endpoint ratio is $79.6$. In the 618-chunk importance sample, the ratio of the largest pooled channel second moment to the median reaches 78.4 at \texttt{L18} and 32.9 at \texttt{L19} (Table~\ref{tab:full_alloc}). Of these two statistics, only channel ratios enter the allocation rule in \S\ref{sec:mckp}.

\section{Loop-aware expert pruning (LA-REAP)}
\label{sec:lareap}

\subsection{Pass-specific scores and a visual quota}

We evaluate two pooled variants of the router-weighted criterion~\citep{lasby2026reap}. The conditional mean divides each expert's summed contribution by its own activation count. The mass variant divides by the total number of token positions. The first can favor rarely active experts. Both discard pass identity.

For physical layer $l$, let $P_l=3$ in the core and $P_l=1$ elsewhere. Let $T_{l,j}^{(p)}$ contain positions routed to expert $j$ on pass $p$, $g$ the routing weight supplied to the expert module and $f$ the expert output before weighting. We compute norms and weighted contributions in FP32 and sum them in a float64 accumulator,
\begin{equation}
  A_{l,j}^{(p)} = \sum_{t \in T_{l,j}^{(p)}} g_{l,j}^{(p)}(t)\,\bigl\|f_{l,j}^{(p)}(t)\bigr\|_2,
  \qquad
  N_{l,j}^{(p)} = \bigl|T_{l,j}^{(p)}\bigr|,
\end{equation}
We combine the conditional mean and total mass by their geometric mean,
\begin{equation}\label{eq:hybrid}
  H_{l,j}^{(p)} = \sqrt{\frac{A_{l,j}^{(p)}}{\max\!\bigl(N_{l,j}^{(p)}, 1\bigr)} \cdot \frac{A_{l,j}^{(p)}}{N_{\mathrm{tokens}}^{(p)}}}
  \;\cdot\; \mathbf{1}\!\bigl[N_{l,j}^{(p)} \ge \tau_{\min}\bigr],
  \qquad
  \tilde{H}_{l,j}^{(p)} = \frac{H_{l,j}^{(p)}}{\frac{1}{E}\sum_{k=0}^{E-1} H_{l,k}^{(p)} + \epsilon}.
\end{equation}
We use $\tau_{\min}=1$ and $\epsilon=10^{-12}$. Here $N_{\mathrm{tokens}}^{(p)}$ counts all token positions on pass $p$. If the mean score is at most $\epsilon$, we return a zero vector. For active experts, $H_{l,j}^{(p)} = A_{l,j}^{(p)} / \sqrt{N_{l,j}^{(p)} N_{\mathrm{tokens}}^{(p)}}$. We combine the normalized scores across passes as follows.
\begin{equation}
  S_{l,j}^{\mathrm{LA\text{-}REAP}}
  = \alpha \max_{p \in \{0,1,2\}} \tilde{H}_{l,j}^{(p)}
  \;+\; (1 - \alpha) \sum_{p=0}^{2} w_p\,\tilde{H}_{l,j}^{(p)},
  \qquad \alpha = 0.5,\;\; w = (0.25, 0.35, 0.40).
\end{equation}
The $\max_p$ term protects experts with high scores on a single pass. The weighted mean slightly favors the last pass. For single-pass layers we use the normalized score directly.

\paragraph{Visual quota.} Text positions outnumber visual patches by more than 30 to 1 in this sample. For each Prelude layer, we recompute the same saliency criterion on patch positions alone (\texttt{image\_token\_id} 200054). We reserve up to $\lfloor 0.15K\rfloor$ places for the highest positive visual scores, nine at $K=64$. We fill the remaining places by the combined ranking, breaking ties by ascending expert index. The quota applies to all pass-specific variants. Neither pooled baseline uses it.

\subsection{Native tensor slicing and router distillation}

We slice 184 expert-indexed tensors along the expert axis, preserving the storage types of the selected weights, scales and router rows. We leave scalar scale denominators, dense attention weights, vision weights and the drafter unchanged during slicing.

\paragraph{Router distillation.} After slicing, we update 3.78M router, cross-pass, and attention-residual parameters by forward KL distillation against cached top-64 teacher probabilities. The expert weights remain fixed. We refer to the sliced model as Tier-0 and the updated model as Tier-1.

An initial ten-epoch run with 32.09M trainable parameters on a 36.8K-token cache lowered training KL from 0.2953 to 0.0654 but increased validation KL from 0.5255 to 0.5896. The second run used a different corpus and parameter set. It made 57 AdamW updates with four 512-token chunks per update, cosine decay from $5\times10^{-5}$ to $5\times10^{-6}$ and weight decay 0.01. Among steps 0, 20, 40 and 57, step 40 had the lowest validation KL (0.51815). After saving and reloading, the score was 0.51929. We report the latter value. This comparison cannot isolate the effect of epoch count.

\subsection{Ablations at 64 experts per layer}

We evaluate 24 consecutive 512-token chunks of WikiText-2 test text~\citep{merity2017wikitext} and six synthetic interface prompts (1,372 positions, including patches). We use the full vocabulary, with teacher log probabilities cached in FP16. Mean forward Kullback--Leibler divergence (KLD, in nats) and top-1 agreement count every logit position. WikiText perplexity uses next-token targets within each chunk. Both the choice of pruning rule and the Tier-1 checkpoint use this same validation set.

Table~\ref{tab:lareap_ablation} distinguishes masking router choices in the original model from evaluating a reloaded, physically sliced checkpoint. Among masked hybrid variants, combining the maximum and weighted mean lowers KLD from 0.5768 to 0.5260 relative to the maximum alone. Using the mass criterion, changing from pooled scoring to pass-specific scoring \emph{with the quota} lowers KLD from 0.5793 to 0.5484. There is no matched pooled-hybrid or quota-free pass-specific run, so these data cannot isolate the contribution of pass stratification.

\begin{table}[tbp]
\centering
\caption{\textbf{Validation results with 64 of 128 experts per layer.} Above the divider we mask experts in memory. Below it we reload the sliced models. Agreement is with the unpruned teacher. Lower KL and perplexity (PPL) are better. Teacher PPL is 9.093.}
\label{tab:lareap_ablation}
\small
\setlength{\tabcolsep}{3pt}
\begin{tabular*}{\linewidth}{@{\extracolsep{\fill}}lrrrrr@{}}
\toprule
Variant & Overall KL & Agreement & UI KL & UI agreement & Text PPL \\
\midrule
Frequency & 1.0628 & 70.27\% & 6.8688 & 21.06\% & 13.154 \\
Pooled conditional mean & 0.7337 & 66.62\% & 2.2452 & 42.06\% & 14.815 \\
Pooled mass & 0.5793 & 72.47\% & 2.2585 & 36.81\% & 12.944 \\
Pass mean + quota & 0.7108 & 67.75\% & 2.0739 & 45.41\% & 14.690 \\
Pass mass + quota & 0.5484 & 72.79\% & 1.9404 & 40.09\% & 12.929 \\
Hybrid + quota, max only & 0.5768 & 72.36\% & 2.0774 & 41.69\% & 13.071 \\
Hybrid + quota, $\alpha=0.5$ & 0.5260 & 73.41\% & 1.6572 & 48.54\% & 12.927 \\
\midrule
Hybrid, sliced (Tier-0) & 0.5255 & 73.36\% & 1.6471 & 48.18\% & 12.944 \\
Hybrid, ten-epoch run & 0.5896 & 73.20\% & 1.7450 & 44.97\% & 14.350 \\
Hybrid, step 40 (Tier-1) & 0.5193 & 73.46\% & 1.6287 & 48.40\% & 12.875 \\
\bottomrule
\end{tabular*}

\end{table}

\begin{figure}[tbp]
  \centering
  \includegraphics[width=\linewidth]{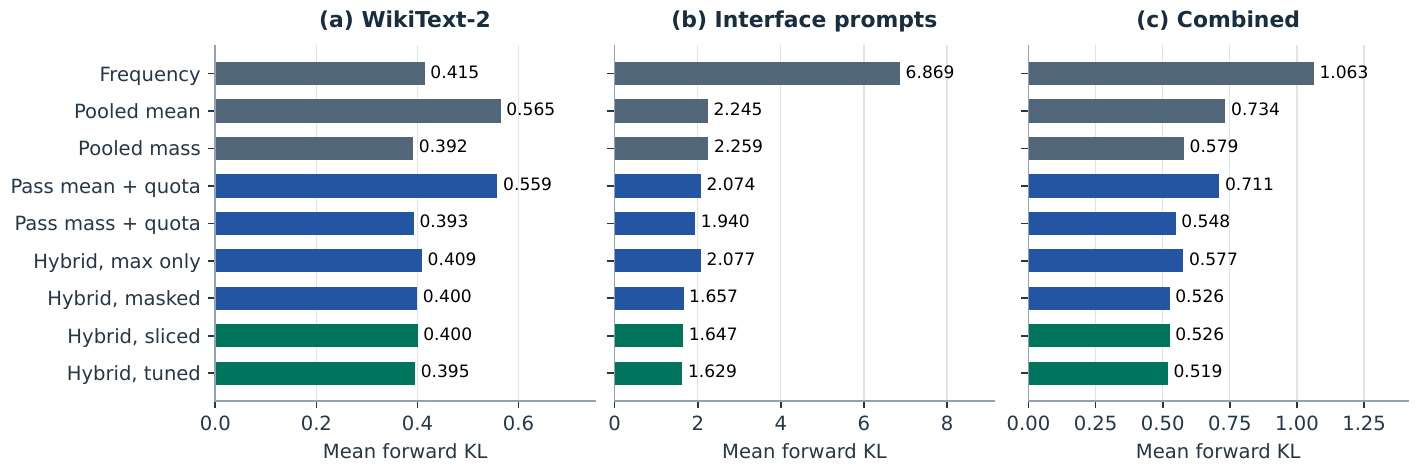}
  \caption{\textbf{KL by input type.} The three panels have different horizontal scales. All hybrid variants use the visual quota. The masked hybrid uses $\alpha=0.5$ unless indicated. The tuned checkpoint is step 40.}

  \label{fig:lareap}
\end{figure}

\paragraph{Domain dependence.} The tuned checkpoint reduces combined KLD by 10.4\% relative to the stronger pooled mass baseline, by 29.2\% relative to the pooled conditional mean and by 1.2\% relative to the same sliced model before tuning. Given the logged overall and interface means $D$ and $D_{\rm UI}$, the WikiText mean is $(13660D-1372D_{\rm UI})/12288$. Against pooled mass, interface KLD falls from 2.2585 to 1.6287, while WikiText KLD rises from 0.3918 to 0.3954 (Figure~\ref{fig:lareap}). If these two domain means are held fixed, the aggregate ranking reverses when the interface share drops below about 0.58\% of positions. Its observed share is 10.04\%. Lower next-token perplexity can coincide with higher teacher divergence because these metrics compare against different targets.

\subsection{Calibration integrity and excluded runs}
\label{sec:integrity}

Two subsequent profiles, for a 180-sequence sparsity sweep and a 600-sequence coding variant, contain nonfinite sums of weighted norms at every layer from \texttt{L6} to \texttt{L23}. Each affected layer has at least one pass without a positive finite contribution. The ranking code maps nonfinite scores to zero. In the coding manifest, all scores are zero at \texttt{L16--L23}, where index order selects experts 0--63. We exclude both experiments from the analysis. Their results in the earlier \href{https://doi.org/10.5281/zenodo.25058774}{Zenodo version} cannot establish a sparsity threshold or an effect of domain specialization.

For the separate 240-sequence profile analyzed above, the archived manifest records strictly positive minimum composite scores in all 24 layers. The per-pass similarities are also finite. These checks cannot rule out individual missing contributions because the raw pass accumulators for this run are unavailable. Appendix~\ref{app:repro} identifies the records used for these checks.

\section{Mixed-precision quantization and scale distillation (LA-Quant)}
\label{sec:laquant}

Algorithm~\ref{alg:mckp} retains all 128 experts. We target language-model file budgets of 8.445 and 7.745\,GB. The names 2.6bpw and 2.4bpw denote approximate bits per weight, calculated over 26.07B language-model parameters. The separate vision projector and drafter are excluded from these file sizes.

\subsection{Signed four-level \texttt{Q2\_0} quantization}
\label{sec:q20}

For most down projections we use \texttt{Q2\_0}, which stores one FP16 scale and 64 two-bit codes in 18 bytes (2.25 bits per weight). In a preliminary conversion using \texttt{llama-quantize} we observed positive scales with no use of code 3 in the inspected blocks. This motivated a search over both scale signs. We make no claim about other builds or all tensors in the original file.

The \texttt{ggml} dequantizer reconstructs each weight as
\begin{equation}
  \hat{w}_i = d \cdot (q_i - 1), \qquad q_i \in \{0, 1, 2, 3\}, \quad d \in \mathbb{F}_{16}\text{ (signed)},
\end{equation}
so either sign can represent the larger-magnitude tail of a block. The existing decoder supports both signs.

\begin{algorithm}[tbp]
\caption{Signed four-level \texttt{Q2\_0} quantization by alternating least squares}
\label{alg:q20}
\small
\begin{algorithmic}[1]
\Require Unscaled weights $W\in\R^{M\times64}$, importance $h$ (input second moment plus 5\% of its channel mean), $T=4$ iterations, scale multiplier $\gamma_b$
\Ensure Packed GGML \texttt{block\_q2\_0} bytes (\texttt{uint8}, $18$\,B/block)
\State Normalize per-block importance $u_{b,i} \gets h_{b,i} / \max(\mathrm{mean}_j(h_{b,j}), 10^{-12})$ \Comment{$u_{b,i}=1$ if unweighted}
\State $\sigma_b \gets \max\{10^{-8},\sqrt{\sum_i u_{b,i} W_{b,i}^2 / \max(\sum_i u_{b,i},10^{-8})}\}$
\State Initialize $\mathcal{E}_b^* \gets +\infty$, $d_b^* \gets 0$, $q_b^* \gets \mathbf{1}$
\For{$s \in \{+1, -1\}$ and $c \in \{0.75, 0.95, 1.15, 1.40\}$}
  \State $d_b \gets s \cdot c \cdot \sigma_b$
  \For{$t = 1 \dots T$} \Comment{Importance-weighted alternating least squares}
    \State $\tilde{q}_{b,i} \gets \mathrm{clip}\bigl(\mathrm{round}(W_{b,i} / d_b),\,-1,\,2\bigr)$
    \State $d_{\rm new} \gets \dfrac{\sum_{i=1}^{64} u_{b,i} W_{b,i} \tilde{q}_{b,i}}{\max\!\bigl(\sum_{i=1}^{64} u_{b,i} \tilde{q}_{b,i}^2,\, 10^{-8}\bigr)}$
    \State If $|d_{\rm new}|>10^{-8}$, set $d_b \gets d_{\rm new}$
  \EndFor
  \State $d_b^{\mathrm{fp16}} \gets \mathrm{cast}_{\mathbb{F}_{16}}(d_b)$
  \State Project onto $[-1,2]$ as in the inner loop using $d_b^{\mathrm{fp16}}$ to get $\tilde{q}_{b,i}^{\mathrm{fin}}$, or set it to 0 for a zero scale
  \State $\mathcal{E}_b \gets \sum_{i=1}^{64} u_{b,i} \bigl(W_{b,i} - d_b^{\mathrm{fp16}} \tilde{q}_{b,i}^{\mathrm{fin}}\bigr)^2$
  \State Update $(d_b^*, q_b^*) \gets (d_b^{\mathrm{fp16}}, \tilde{q}_b^{\mathrm{fin}} + 1)$ wherever $\mathcal{E}_b < \mathcal{E}_b^*$
\EndFor
\State For $\gamma_b\ne1$, rescale $d_b^*\gets\mathrm{cast}_{\mathbb F_{16}}(\gamma_b d_b^*)$ and project the codes again
\State Pack $(d_b^* \in \mathbb{F}_{16},\, q_b^* \in \{0,1,2,3\}^{64})$ into standard 18-byte \texttt{block\_q2\_0} layout
\end{algorithmic}
\end{algorithm}

Algorithm~\ref{alg:q20} tries eight initializations and recomputes the codes after FP16 rounding. The sensitivity probe uses $\gamma_b=1$. The CPU build script defaults to a post-search multiplier of 1.055 for both targets. The allocation reports omit command-line overrides, so we cannot establish the exact setting for the distributed binaries. We do not have a controlled downstream comparison that isolates this encoder change.

\subsection{Importance regularization and empirical bit allocation}
\label{sec:mckp}

\paragraph{Regularizing input statistics.} Some experts receive relatively few observations. For each expert tensor in the 618-chunk importance matrix, we shrink per-expert channel moments toward a pooled estimate. With counts $N_e$ floored at one, $\bar{h}_c=\sum_e S_{e,c}/\sum_e N_e$ and a fixed pseudo-count $\tau=2000$, we use
\begin{equation}\label{eq:shrinkage}
  \hat{h}_{e,c} = \frac{S_{e,c} + \tau\,\bar{h}_c}{N_e + \tau},
  \qquad
  \hat{h}^{\mathrm{cap}}_{e,c} = \min\!\Bigl(\hat{h}_{e,c},\; \exp\!\bigl(\mathrm{med}_c(\log \hat{h}_{e,c}) + 5.0 \cdot 1.4826 \cdot \mathrm{MAD}_c(\log \hat{h}_{e,c})\bigr)\Bigr),
\end{equation}
where the median absolute deviation (MAD) is taken over channels within one expert. For the logarithm we floor its argument at $10^{-12}$ and floor the MAD at $10^{-4}$. Only down projections receive the cap. Two-dimensional attention statistics are left unchanged.

\paragraph{Allocation objective.} Each of 24 layers contributes a gate/up tensor and a down tensor. For each tensor $i$ we choose one format $m$ of size $b_{i,m}$ bytes, reserving $B_{\rm fix}=1.24$\,GB for other weights. This gives a multiple-choice knapsack problem (MCKP),
\begin{equation}\label{eq:allocation}
\begin{aligned}
  \min_{x_{i,m}\in\{0,1\}} &\sum_{i,m} x_{i,m}c_{i,m},\qquad
  \sum_{m\in\mathcal M_i} x_{i,m}=1\quad(\forall i),\qquad B_{\rm fix}+\sum_{i,m} x_{i,m}b_{i,m}\le B_{\max},\\
  c_{i,m}&=a_{i,m}u_i
  \left[0.88\,\Delta_i^{\rm text}+0.12\,r\,\Delta_i^{\rm vis}\right].
\end{aligned}
\end{equation}
Each $\Delta_i$ measures the increase in forward KL when only tensor $i$ is replaced with its signed \texttt{Q2\_0} approximation, floored at $10^{-6}$. We probe nine text and three vision items. We use $r=\sum_i\Delta_i^{\rm text}/\sum_i\Delta_i^{\rm vis}=0.20678$ to equalize aggregate scales. Each probe uses the original importance moments and includes all visits to the shared tensor. In the code the division by the visit count cancels the solver's multiplication by that count. The empirical objective therefore has no extra factor for repeated layers or their energy. The coefficients below are heuristics for this architecture.

Let $L$ denote the physical layer of tensor $i$. For down projections, $a_{i,m}=1$ for \texttt{Q2\_0} and 0 for \texttt{NVFP4}, with only \texttt{Q2\_0} allowed at \texttt{L20--L23}. Let $o_L$ be the pooled channel maximum divided by the median. Then
\[
 u_i=0.65\max\{1,o_L/\mathrm{median}_{k}(o_k)\}^{0.55}
 \begin{cases}1.85 & L\in\{5,17,18,19\},\\1 & \text{otherwise}.\end{cases}
\]
For gate/up projections, $u_i=5$ for $L\ge19$, $1.55$ for $L\in\{16,17\}$, and 1 elsewhere. In order of \texttt{IQ1\_S}, \texttt{IQ1\_M}, \texttt{IQ2\_XXS}, \texttt{IQ2\_XS}, and \texttt{IQ2\_S}, the format factors $a_{i,m}$ are $0.825,0.594,0.372,0.223,0.160$. We exclude the first two formats from \texttt{L5} onward. The profiling code uses ratios of KL increments from selected Unsloth gate/up tensors to the corresponding \texttt{Q2\_0} probes, enforces a monotone ordering and interpolates \texttt{IQ1\_M}. These saved factors approximate relative errors. The underlying ratio samples are unavailable. The objective neglects interactions among replacements.

\begin{algorithm}[tbp]
\caption{Precision allocation under a file budget and GGUF construction}
\label{alg:mckp}
\small
\begin{algorithmic}[1]
\Require Converted model, input moments, probe increments, channel ratios and budget $B_{\max}$
\Ensure Base GGUF within the byte budget
\State Shrink expert moments and cap outliers for down projections using Eq.~\eqref{eq:shrinkage}
\State Compute $c_{i,m}$ from Eq.~\eqref{eq:allocation} for each feasible format and discard dominated size--cost pairs
\State Subtract fixed overhead and the cheapest feasible format sizes from the budget
\State Use dynamic programming on discretized residual capacity, then backtrack the formats
\State Verify the byte bound and generate one rule per tensor, keeping 32 attention controls in BF16
\State Invoke mainline \texttt{llama-quantize b12818} with regularized imatrix and generated rules
\State Repack each \texttt{Q2\_0} tensor using Algorithm~\ref{alg:q20} and verify final file size
\end{algorithmic}
\end{algorithm}

\subsection{Differentiable dequantization and anchored scale distillation}
\label{sec:distill}

The packed integer codes stay fixed throughout distillation. We optimize block scales and applicable minimum scales throughout the model, along with FP32 outer scales at \texttt{L0--L19}. These values occupy fixed offsets in GGUF, so updating them preserves file size.

\paragraph{Differentiable dequantization.} The PyTorch implementation in \path{src/inkling_prune/quant/gguf_blocks.py} unpacks GGML blocks so gradients can flow through the scale parameters at every visit. The saved discrete codes constrain the update. With a zero initial scale, a multiplicative update cannot make it nonzero. Two A100-40GB tuning runs took 35.2 and 40.2 minutes, with peak memory of 26.72 and 24.88\,GiB for 2.6 and 2.4\,bpw, respectively.

\paragraph{Scale parameterization.} We represent changes relative to the initial scale $d_0$ using
\begin{equation}
  d_{\mathrm{eff}} = d_0 \odot m_d, \qquad m_d \text{ initialized to } \mathbf{1} \in \R^{N_{\mathrm{blocks}}},
\end{equation}
and use analogous multipliers for minimum and outer scales. We penalize deviations from the initial values. With $\mathcal T$ the set of trainable multiplier tensors and $B$ a batch of sequences, the loss is
\begin{equation}\label{eq:loss}
  \mathcal{L}_{\mathrm{LA\text{-}Quant}}(m)
  =\frac{1}{|B|}\sum_{x\in B}\frac{1}{n_x}\sum_{t=1}^{n_x}
   \kl\!\left(P_T^{(64)}(\cdot\mid x_{<t})\,\|\,P_S(\cdot\mid x_{<t};m)\right)
  \;+\;
  \lambda_{\mathrm{anc}} \cdot \frac{1}{|\mathcal{T}|}\sum_{\theta \in \mathcal{T}} \mathrm{mean}\!\bigl((\theta - \mathbf{1})^2\bigr),
\end{equation}
where $n_x$ counts scored positions. We renormalize the teacher on its cached top 64 tokens and gather those entries from the student's full-vocabulary log softmax. Temperature is one. The anchor coefficient is $10^{-2}$. Each multiplier tensor receives equal weight in the penalty, irrespective of its size. AdamW uses zero weight decay, warmup and cosine decay. Both logs end at step 18 and select step 15. Algorithm~\ref{alg:distill} gives launcher defaults for the learning rate and batching. The 210 sequences describe cache capacity. With eight sequences per update, step 15 would use only 120 sequence presentations. The logs omit runtime overrides. There is no matched run with the anchor disabled.

\begin{algorithm}[tbp]
\caption{Distilling GGUF scales with an $L_2$ penalty}
\label{alg:distill}
\small
\begin{algorithmic}[1]
\Require Base GGUF $\mathcal G_0$, top-64 cache (210 sequences, about 120K tokens available), 28 monitoring items, 18 logged steps, default peak learning rate $1.5\times10^{-3}$, $\lambda_{\rm anc}=10^{-2}$
\Ensure Tuned, disk-verified GGUF $\mathcal{G}^*$ (identical file size and format layout to $\mathcal{G}_0$)
\State Attach differentiable scale modules to all $49$ quantized tensors ($48$ MoE + \texttt{output.weight}) and $40$ FP32 outer \texttt{.scale} tensors ($272.5\text{M}$ params on 2.6\,bpw; $208.8\text{M}$ on 2.4\,bpw), keeping packed \texttt{uint8} payloads frozen
\State Initialize all multipliers and the best state $m^*$ to $\mathbf{1}$
\For{optimization step $s=1,\ldots,18$}
  \State Accumulate the KL term in Eq.~\eqref{eq:loss} over eight sequences per update (default), grouping up to four equal-length text sequences per micro-batch and processing vision sequences individually
  \State Backpropagate $L_2$ anchor loss $\lambda_{\mathrm{anc}} \cdot \frac{1}{|\mathcal{T}|}\sum_{\theta\in\mathcal{T}}\mathrm{mean}((\theta - \mathbf{1})^2)$
  \State Clip gradient norm to 1 and step AdamW and the scheduler
  \State Clamp multipliers to $[-3,3]$ for signed scales, $[0,3]$ for \texttt{NVFP4}, and $[0.05,3]$ for outer scales
  \If{$s\in\{10,15,18\}$ and validation score improves over the best so far, including step 0}
    \State Update $m^* \gets \mathrm{clone}(m)$ \Comment{Selected $s^*=15$ for both 2.6\,bpw and 2.4\,bpw}
  \EndIf
\EndFor
\State Patch $d_{\mathrm{eff}}(m^*)$ in-place at exact GGUF binary byte offsets $\to \mathcal{G}^*$
\State Reload the exported weights, evaluate the 92-item cache and check generation with \texttt{llama-cli}
\end{algorithmic}
\end{algorithm}

\section{Experimental evaluation}
\label{sec:eval}

\subsection{Protocol and hardware}

\paragraph{Data screening.} The initial pruning calibration script checks text against benchmark questions or prompts from GSM8K~\citep{cobbe2021gsm8k}, HumanEval~\citep{chen2021humaneval}, sanitized MBPP~\citep{austin2021mbpp}, ARC-Challenge~\citep{clark2018arc} and five interface tasks using word 13-grams and normalized substrings. It logs zero removals. The quantization pipeline also attempts to index MMLU-Pro~\citep{wang2024mmlupro}, IFEval, MATH-500 and the 64 evaluation prompts. Indexing can skip unavailable sources. The separate Tier-1 text loader does not apply this filter. HellaSwag is absent from the screening lists. We cannot certify disjointness from training or exclude paraphrases and pretraining exposure.

\paragraph{Hardware.} The local system comprises an RTX~3060 (12,288\,MiB), an Intel Core i5-10400, and 16\,GB of host RAM running Windows 11. We serve GPU-resident models with \texttt{llama.cpp b12818} using
\begin{center}
\verb|-ngl 99 -np 1 -lm none -fa on -ctk q8_0 -ctv q8_0 --cache-ram 0 --jinja|
\end{center}
Multimodal serving adds a 0.639\,GB projector, and speculative decoding adds the 0.504\,GB \textsc{DSpark} drafter. Device usage is sampled at roughly 100\,ms intervals. The 27.82\,GB \texttt{Q8\_0} reference ran on an A100-40GB. We use it as a task reference and make no speed comparisons across the two devices.

\subsection{Forward KL after export and reuse of evaluation data}
\label{sec:reuse}

For KLD we compare GGUF weights loaded in PyTorch against cached teacher log probabilities. We renormalize the top 256 teacher entries and use a full student softmax. This differs from the full-vocabulary teacher in Table~\ref{tab:lareap_ablation}. Even identical logits would give $-\log P_T(\mathrm{top}\ 256)$ per position after truncation. A separate generation check uses \texttt{llama.cpp}.

The cache covers 64 replies to \path{mlabonne/open-perfectblend} prompts, 12 synthetic interface prompts and 16 code sequences. For prose, scoring begins at the last prompt position and includes the final next-token prediction after each reply. The 10,905 reply tokens therefore give 10,969 scored positions. We score 844 post-image positions and 8,192 code positions. The interface generator shares six seeds with the pruning validation set, which scores the entire input.

\begin{figure}[tbp]
  \centering
  \includegraphics[width=\linewidth]{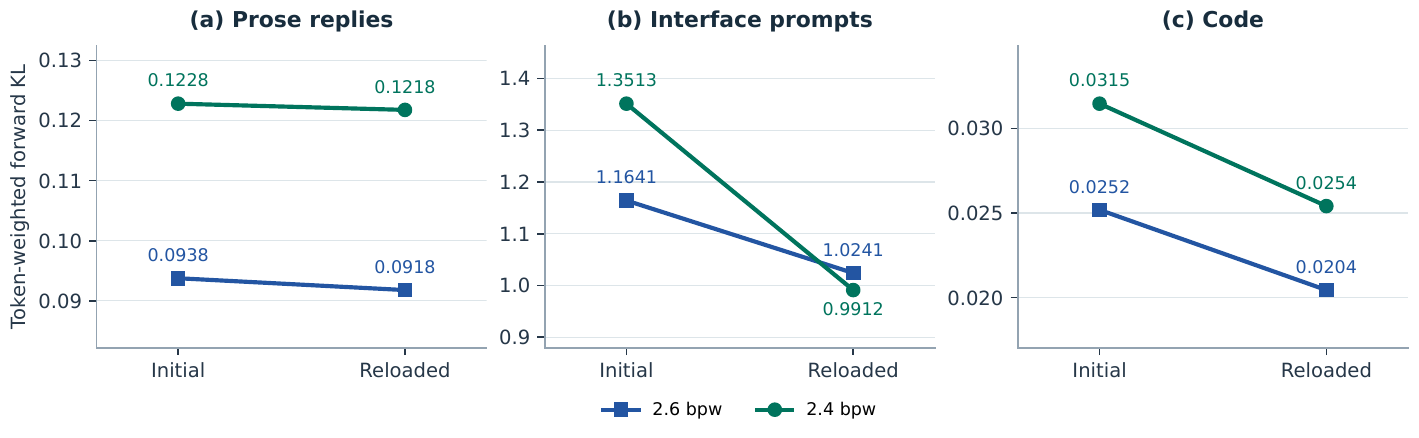}
  \caption{\textbf{Scale updates at two budgets.} Each line connects a base checkpoint to its tuned version after disk reload. Panel scales differ. The reductions are larger for interface prompts and code than for prose.}

  \label{fig:laquant}
\end{figure}

We monitor the first 16 prose, six interface and six code items during tuning. Selection minimizes token-weighted prose KLD plus 0.25 times token-weighted interface KLD. The allocation probe uses prose indices $0,7,\ldots,56$ and interface indices $0,4,8$ (zero-based). Table~\ref{tab:kld92} and Figure~\ref{fig:laquant} therefore report development results.

\begin{table}[tbp]
\centering
\caption{\textbf{Forward KL on all 92 items, including selection data.} Means weight each scored position equally within each domain. The prose median weights replies equally. File size excludes the projector and drafter.}
\label{tab:kld92}
\small
\setlength{\tabcolsep}{4.5pt}
\begin{tabular*}{\linewidth}{@{\extracolsep{\fill}}lrrrrr@{}}
\toprule
Checkpoint & GB & Prose mean & Prose median & UI mean & Code mean \\
\midrule
Unsloth \texttt{UD-IQ2\_XXS} & 8.486 & 0.06712 & 0.04893 & 0.92880 & 0.01530 \\
Ora 2.6 & 8.449 & 0.07322 & 0.06429 & 1.45852 & 0.01805 \\
LA-Quant 2.6, initial & 8.438 & 0.09375 & 0.08613 & 1.16413 & 0.02519 \\
LA-Quant 2.6, tuned & 8.438 & 0.09179 & 0.08240 & 1.02409 & 0.02045 \\
\midrule
Ora 2.4 & 7.764 & 0.08146 & 0.06304 & 1.73393 & 0.02327 \\
LA-Quant 2.4, initial & 7.738 & 0.12280 & 0.11486 & 1.35125 & 0.03146 \\
LA-Quant 2.4, tuned & 7.738 & 0.12176 & 0.11389 & 0.99116 & 0.02541 \\
\bottomrule
\end{tabular*}

\end{table}

Both tuned files reduce the three domain means relative to initialization. At 2.4\,bpw the relative reductions are 0.8\% on prose, 26.6\% on interface prompts and 19.2\% on code. At similar file sizes, \laquant{} has lower interface KLD than Ora and higher prose and code KLD. The slightly larger Unsloth file has the lowest KLD in all three domains. Interface KLD measures next-token fidelity after the image. It does not measure click accuracy.

\paragraph{Sensitivity to reuse.} Removing the union of probes and monitored items leaves 57 items. Table~\ref{tab:subset} shows the same directional tradeoff at both budgets. This post hoc subset comes from the original development pool and cannot serve as an independent test. The five remaining images come from one generator.

\begin{table}[tbp]
\centering\small
\caption{\textbf{Post hoc comparison outside the explicit probe and monitoring subsets.} The final column counts items on which \laquant{} has lower KL than Ora. Means are weighted by scored positions.}
\label{tab:subset}
\begin{tabular*}{.92\linewidth}{@{\extracolsep{\fill}}llrrr@{}}
\toprule
Budget & Domain & LA-Quant & Ora & Lower KL for LA-Quant \\
\midrule
2.6 bpw & Prose & 0.09580 & 0.07646 & 9/42 \\
        & Interface & 1.00034 & 1.52447 & 5/5 \\
        & Code & 0.02248 & 0.02019 & 2/10 \\
\midrule
2.4 bpw & Prose & 0.12586 & 0.08622 & 4/42 \\
        & Interface & 0.98848 & 1.72540 & 5/5 \\
        & Code & 0.02906 & 0.02539 & 2/10 \\
\bottomrule
\end{tabular*}
\end{table}

\subsection{Tensor substitutions in a development checkpoint}
\label{sec:forensics}

To investigate the difference in prose KLD, we exchanged tensor families between a development build of \laquant{} and Unsloth on an NVIDIA L4. The development build, labeled \texttt{v5} in the swap logs, uses \texttt{b12818} and signed \texttt{Q2\_0}. It is a distinct checkpoint from the pre-tuning models in Table~\ref{tab:kld92}. Table~\ref{tab:swap} reports the smaller diagnostic sample.

\begin{table}[tbp]
\centering
\caption{\textbf{Tensor swaps on ten prose, four vision, and four code items.} Rows B--E start from A and import the specified Unsloth tensors. F is the full reference. All columns give token-weighted forward KL.}
\label{tab:swap}
\small
\setlength{\tabcolsep}{6pt}
\begin{tabular}{@{}llrrr@{}}
\toprule
\textbf{ID} & \textbf{Substitution} & \textbf{Prose KL $\downarrow$} & \textbf{UI KL $\downarrow$} & \textbf{Code KL $\downarrow$} \\
\midrule
\texttt{A} & LA-Quant development checkpoint & 0.09365 & 1.18561 & 0.02260 \\
\texttt{B} & \texttt{A} + Unsloth non-MoE tensors only & 0.08392 & 1.08307 & 0.02051 \\
\texttt{C} & \texttt{A} + Unsloth \texttt{ffn\_down} map (8 layers) & 0.08815 & 1.24901 & 0.02337 \\
\texttt{D} & \texttt{A} + all 24 Unsloth \texttt{ffn\_down} tensors & 0.08090 & 1.34113 & 0.02018 \\
\midrule
\texttt{E2} & \texttt{A} + Unsloth \texttt{ffn\_gate\_up} on \texttt{L16--L23} (8 layers) & 0.07809 & 1.01399 & 0.01945 \\
\texttt{E1} & \texttt{A} + Unsloth \texttt{ffn\_gate\_up} on 11 \emph{identical-type} layers & 0.06815 & 1.29057 & 0.01968 \\
\texttt{E} & \texttt{A} + all 24 Unsloth \texttt{ffn\_gate\_up} tensors & 0.05062 & 1.03683 & 0.01560 \\
\texttt{F} & Pure Unsloth \texttt{UD-IQ2\_XXS} (reference) & 0.04541 & 0.95859 & 0.01200 \\
\bottomrule
\end{tabular}
\end{table}

Replacing only the 24 gate/up tensors closes $(0.09365-0.05062)/(0.09365-0.04541)=89.2\%$ of the prose KLD gap on this sample. Replacing only the 11 gate/up tensors with matching format identifiers reduces KLD by 0.02550. Swapping the down projections also reduces prose KLD but increases vision KLD from 1.18561 to 1.34113.

These substitutions change stored weights and can also change their formats and file sizes. This diagnostic cannot establish the cause of the final models' relative performance or identify Unsloth's quantization algorithm.

\subsection{RTX 3060 memory, throughput, and downstream performance}
\label{sec:rtx3060}

Table~\ref{tab:main_rtx3060} reports task and throughput measurements. The native completion harness uses greedy generation. We use the full 164 HumanEval problems, the first 100 sanitized MBPP test problems and the first 60 GSM8K test questions. HumanEval and MBPP allow 1,024 generated tokens and a five-second test timeout. The MBPP prompt includes the assertions used for scoring, so this measures passing visible tests. GSM8K allows 1,536 tokens and compares the last extracted number to the reference.

The Tool column uses 100 prompts cycling through four templates. Each prompt specifies the tool name and required argument keys. The unconstrained scorer checks parseable JSON, the expected name and key presence, without validating the values or executing an action. We report the equally weighted mean of four ratios to \texttt{Q8\_0} for complete runs. This average includes the saturated Tool column and the visible-test task.

\begin{table}[tbp]
\centering
\caption{\textbf{Local inference and downstream scores.} File sizes use decimal GB and GPU memory uses GiB. Prompt processing (pp) and generation (tg) are in tokens/s. DSpark shows mean decode rate, mean acceptance and peak device memory. GUI entries give successes and seconds per step for marked targets and raw coordinates. Generation uses effort 0 for HumanEval (HE), MBPP and Tool, and 0.2 for GSM8K.}
\label{tab:main_rtx3060}
\footnotesize
\setlength{\tabcolsep}{1.5pt}
\begin{tabular*}{\linewidth}{@{\extracolsep{\fill}}lrrrrr@{}}
\toprule
Model & GB & pp/tg & 64K tg (GiB) & DSpark (accept., GiB) & GUI marks / pixels \\
\midrule
\textbf{128E \texttt{Q8\_0}} & 27.82 & --- & --- & --- & --- \\
Unsloth \texttt{UD-IQ2\_XXS} & 8.49 & 944/49.1 & --- & 50.4 (48.7\%, 11.70) & 5/5 (2.90s) / 5/5 (5.30s) \\
Ora \texttt{2.6bpw} & 8.45 & 938/47.9 & 34.4 (11.19) & 51.6 (48.1\%, 11.75) & 5/5 (2.70s) / 5/5 (4.96s) \\
LA-Quant 2.6 & 8.44 & 930/49.2 & 35.3 (11.29) & 55.2 (52.8\%, 11.56) & 5/5 (2.74s) / {5/5 (4.78s)} \\
Ora \texttt{2.4bpw} & 7.76 & 998/49.8 & 35.4 (10.21) & 55.7 (52.8\%, 10.97) & 5/5 (2.80s) / 5/5 (5.12s) \\
LA-Quant 2.4 & {7.74} & 958/50.9 & 36.1 ({10.15}) & {61.8} ({62.2\%}, {10.91}) & {5/5 (2.63s)} / 5/5 (4.95s) \\

\bottomrule
\end{tabular*}\par\smallskip
\begin{tabular*}{\linewidth}{@{\extracolsep{\fill}}lrrrrr@{}}
\toprule
Model & HE-164 & MBPP-100 & Tool-100 & GSM8K-60 & Mean ratio \\
\midrule
\textbf{128E \texttt{Q8\_0}} & 89.0\% & 87.0\% & 100/100 & 91.7\% & 100.0\% \\
Unsloth \texttt{UD-IQ2\_XXS} & 88.4\% & 82.0\% & 100/100 & --- & --- \\
Ora \texttt{2.6bpw} & 87.8\% & 78.0\% & 100/100 & 91.7\% & 97.1\% \\
LA-Quant 2.6 & 85.4\% & {83.0\%} & {100/100} & 88.3\% & 96.9\% \\
Ora \texttt{2.4bpw} & --- & --- & --- & --- & --- \\
LA-Quant 2.4 & 85.4\% & 82.0\% & {100/100} & {93.3\%} & {98.0\%} \\

\bottomrule
\end{tabular*}\par\smallskip
\vspace{3pt}
\parbox{\linewidth}{\footnotesize Dashes denote unavailable or unmatched protocols. The Unsloth GSM8K run used a chat endpoint and a 768-token cap. We omit it from the comparison. The Unsloth log lacks a 64K run. The Ora task suite ran only at 2.6\,bpw. The eight-bit reference ran on an A100 and its GUI run did not complete.}
\end{table}

\begin{figure}[tbp]
  \centering
  \includegraphics[width=\linewidth]{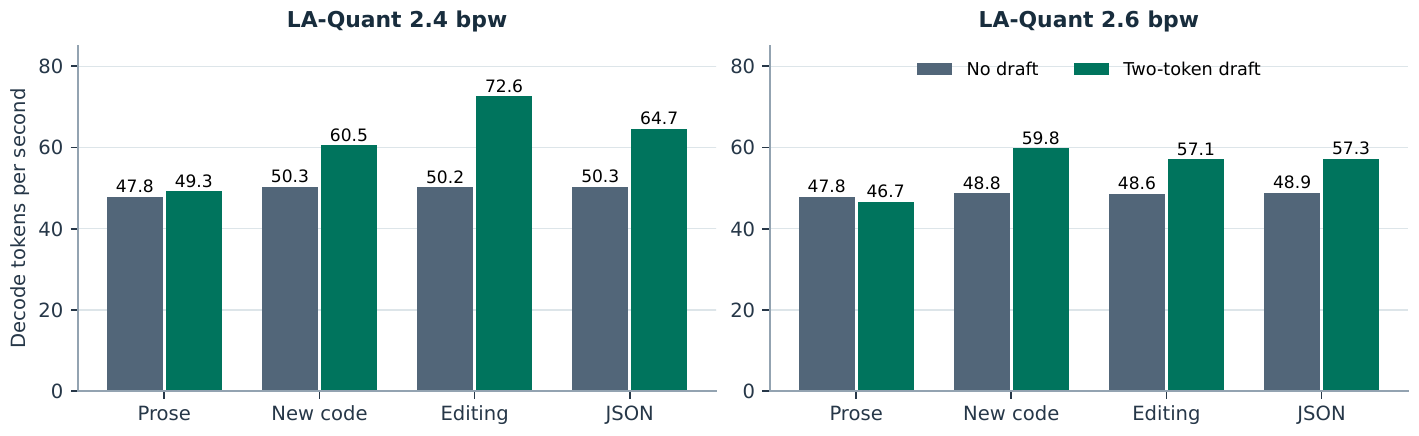}
  \caption{\textbf{Effect of speculative decoding on the same target.} Each bar represents a single 256-token generation. Code editing benefits most at 2.4\,bpw. Prose slows slightly at 2.6\,bpw.}

  \label{fig:pareto_dspark}
\end{figure}

\paragraph{Throughput.} At 2.4\,bpw, adding a two-token draft raises the arithmetic mean decode rate across four prompts from 49.65 to 61.76 tokens/s (24.4\%) at a 16K context limit (Figure~\ref{fig:pareto_dspark}). The gain ranges from 1.45 tokens/s for prose to 22.44 for editing. Total recorded request time for 1,024 generated tokens falls from 25.81 to 22.47 seconds (12.9\%). Decode rates exclude prompt processing and the mean weights prompts equally. Separate \texttt{llama-bench} runs measure 512-token prompt processing and 128-token generation at zero prefill, and generation with 65,536 prefilled tokens. The latter reaches 36.1 tokens/s in 10.15\,GiB.

\paragraph{Task performance.} At 2.4\,bpw the four ratios average 98.0\%. The underlying results differ by task. HumanEval falls from 146 to 140 passes and MBPP from 87 to 82, while GSM8K rises from 55 to 56 correct. At 2.6\,bpw the corresponding counts are 140, 83 and 53. The 2.4\,bpw HumanEval log records seven truncated generations, compared with one for \texttt{Q8\_0}. The five GUI trials per mode give little information about relative accuracy. These measurements alone do not establish equivalence to the eight-bit model.

\subsection{Zero-shot multiple-choice evaluation}
\label{sec:mcqa}

Table~\ref{tab:mcqa} reports zero-shot answer-label accuracy on fixed prefixes of ARC-Challenge~\citep{clark2018arc}, HellaSwag~\citep{zellers2019hellaswag} and MMLU-Pro~\citep{wang2024mmlupro}. For HellaSwag we present four possible endings and score their labels. This differs from ranking full continuation likelihoods. The PyTorch rows compare the unpruned reference with the general 64-expert model after tuning. The GGUF rows compare served checkpoints. The shared log for Unsloth and the general 64-expert GGUF model identifies an A100. The Ora and LA-Quant runs used the RTX 3060.

\paragraph{Scope of MMLU-Pro.} The first 200 test items in \href{https://huggingface.co/datasets/TIGER-Lab/MMLU-Pro/tree/b189ec765aa7ed75c8acfea42df31fdae71f97be/data}{dataset revision \texttt{b189ec76}} all belong to the business category. Nine have fewer than ten choices. The evaluation scripts take this prefix but do not pin the dataset revision. We interpret these results only as a narrow diagnostic. They provide no evidence about coverage across subjects.

\begin{table}[tbp]
\centering
\caption{\textbf{Multiple-choice results by scoring implementation.} Entries give correct answers and percentages on fixed subsets. The BF16 row evaluates the released 128-expert model in PyTorch. The 64-expert rows use the general step-40 model. The two implementations handle answer tokens differently.}
\label{tab:mcqa}
\small
\setlength{\tabcolsep}{3pt}
\begin{tabular*}{\linewidth}{@{\extracolsep{\fill}}llrrr@{}}
\toprule
Scorer & Model & ARC-C (250) & HellaSwag (200) & MMLU-Pro (200) \\
\midrule
PyTorch & 128E BF16 & 238 (95.2\%) & 128 (64.0\%) & 73 (36.5\%) \\
        & LA-REAP 64E & 212 (84.8\%) & 113 (56.5\%) & 38 (19.0\%) \\
\midrule
GGUF & 128E \texttt{Q8\_0} & 238 (95.2\%) & 133 (66.5\%) & 72 (36.0\%) \\
     & Unsloth \texttt{UD-IQ2\_XXS} & 236 (94.4\%) & 129 (64.5\%) & 67 (33.5\%) \\
     & Ora 2.6 & 233 (93.2\%) & 130 (65.0\%) & 33 (16.5\%) \\
     & Ora 2.4 & 237 (94.8\%) & 135 (67.5\%) & 43 (21.5\%) \\
     & LA-Quant 2.6 & 231 (92.4\%) & 117 (58.5\%) & 82 (41.0\%) \\
     & LA-Quant 2.4 & 226 (90.4\%) & 101 (50.5\%) & 83 (41.5\%) \\
     & LA-REAP 64E \texttt{IQ4\_XS} & 213 (85.2\%) & 97 (48.5\%) & 36 (18.0\%) \\
\bottomrule
\end{tabular*}
\end{table}

The PyTorch scorer reads logits for the last token of each space-prefixed answer label. The GGUF scorer searches the top 64 next-token predictions for matching labels after stripping whitespace. It can default to the first option when no label matches. The aggregate logs do not record how often this happens or allow a paired analysis of changes in correctness. A label-frequency shift could therefore reflect the scorer as well as the model.

The 64-expert PyTorch checkpoint scores 17.5 percentage points below the unpruned reference on the MMLU-Pro prefix. Among the two 7.74\,GB GGUF files, \laquant{} scores higher than the pruned model on each of these subsets. On HellaSwag the gap between those files is just four questions, and both trail \texttt{Q8\_0} by at least 32. The higher MMLU-Pro counts for \laquant{} relative to \texttt{Q8\_0} do not establish an improvement. The subsets are small, the item order is fixed and the scorer's fallback rate is unknown.

\section{Related Work}
\label{sec:related}

\paragraph{Recurrent depth.} Universal Transformers~\citep{dehghani2019universal} and subsequent studies of looped networks~\citep{giannou2023looped,saunshi2025reasoning,bae2024relaxed} explore parameter sharing across depth. \citet{lee2026sparse} study how sparsity affects the scaling of looped language models. We examine the separate question of selecting experts after training when one physical layer serves multiple recurrent states.

\paragraph{Expert pruning.} Previous methods use routing frequency, regularization and selective activation~\citep{lu2024notallexperts,muzio2024seermoe}. \reap{}~\citep{lasby2026reap} scores contributions using router weights and expert output norms. Modality-aware expert pruning~\citep{kim2026maep} separates visual and language contributions. Here we aggregate normalized rankings across passes and reserve visual slots in the single-pass Prelude. Our pooled criteria are implementations for this model, without a reproduction of every setting in the original \reap{} experiments.

\paragraph{Quantizing shared weights.} GPTQ, AWQ, QuIP\# and additive quantization~\citep{frantar2023gptq,lin2024awq,tseng2024quipsharp,egiazarian2024aqlm} address weight reconstruction and representation. OmniQuant~\citep{shao2024omniquant} learns clipping and smoothing parameters. For recurrent models, \citet{li2026feedback} examine the effect of calibrating on only the first step. LoopQuant~\citep{zhao2026loopquant} combines cross-loop calibration with loop-specific activation precision. Our constraint is one stored weight format per tensor, shared across all passes. We measure a perturbation after propagating it through the full model.

\paragraph{Scale distillation.} Prior GGUF work already uses KL distillation to train block scales with fixed codes~\citep{ggufscales2026,ora2026inkling2}. We combine that approach with a multiplicative anchor, signed two-bit encoding and allocation under a byte budget. The comparisons evaluate this combination. They do not measure the independent benefit of each component.

\paragraph{Speculative decoding.} Speculative sampling~\citep{leviathan2023speculative} and feature-based drafting~\citep{li2024eagle} reduce decoding latency when the benefit of accepted proposals outweighs verification costs. Our comparison holds the drafter fixed across compressed models and separately measures the effect of enabling it for the same target (\S\ref{sec:rtx3060}).

\section{Limitations and conclusion}
\label{sec:conclusion}

\paragraph{Limitations.} This study covers one previously pruned, looped MoE. We have no matched non-looped control. Validation reuse, incomplete calibration records and the excluded runs in \S\ref{sec:integrity} limit the conclusions about pruning. The quantization allocation uses hand-set weights and a small probe set. The visible-test coding protocol, short task subsets, five GUI trials and single-run decoding measurements limit transfer to other tasks and hardware. A stronger test would separately vary pass aggregation, the visual quota and scale regularization on fresh data while logging item-level predictions and repeated timings.

\paragraph{Conclusion.} The experts ranked highest at the exit of the shared core differ substantially across passes. At 50\% expert sparsity the combined pruning and tuning procedure lowers aggregate validation KL relative to pooled mass, with the gain concentrated on interface prompts. At 7.74\,GB, retaining all experts at low precision yields higher observed multiple-choice scores than the general pruned GGUF checkpoint, but still loses 16 percentage points on HellaSwag relative to the eight-bit reference. The compression choice therefore depends on which predictions and workloads matter at deployment.

\begingroup
\small
\setlength{\bibsep}{3pt plus 0.5pt}
\bibliographystyle{plainnat}
\bibliography{references}
\endgroup

\clearpage
\appendix

\section{Layer allocations and activation statistics}
\label{app:alloc}

Table~\ref{tab:full_alloc} uses \path{results/v200/phase25_allocations.json}. With 1.24\,GB reserved for other weights, estimated file sizes were 8.444 and 7.743\,GB. Dynamic programming used units of 14,036 and 3,355 bytes, respectively, so the solution need not be optimal at byte resolution. The actual files contain 8,438,461,984 and 7,737,751,072 bytes (2.589 and 2.374 bits per language-model weight). In both released GGUF headers the embedding and output matrices use \texttt{IQ4\_XS}. All 32 small attention controls use BF16. The 48 expert tensor formats in each header agree with the corresponding saved allocation.

\begin{table}[htbp]
\centering
\caption{\textbf{Layer allocations and profiles. The labels gu and dn denote gate/up and down projections.}}
\label{tab:full_alloc}
\small
\renewcommand{\arraystretch}{1.23}
\setlength{\tabcolsep}{4.5pt}
\begin{tabular}{@{}clrrllll@{}}
\toprule
\textbf{Layer} & \textbf{Region (Passes)} & \textbf{$E_L$ (\texttt{dn})} & \textbf{Outlier ($\times$)} & \textbf{2.6\,bpw \texttt{gu}} & \textbf{2.6\,bpw \texttt{dn}} & \textbf{2.4\,bpw \texttt{gu}} & \textbf{2.4\,bpw \texttt{dn}} \\
\midrule
\texttt{L00} & Prelude (1$\times$) & 32.2 & 5.56 & \texttt{IQ1\_S} & \texttt{Q2\_0} & \texttt{IQ1\_S} & \texttt{Q2\_0} \\
\texttt{L01} & Prelude (1$\times$) & 136.9 & 5.77 & \texttt{IQ1\_M} & \texttt{Q2\_0} & \texttt{IQ1\_S} & \texttt{Q2\_0} \\
\texttt{L02} & Prelude (1$\times$) & 199.7 & 14.80 & \texttt{IQ1\_S} & \texttt{Q2\_0} & \texttt{IQ1\_S} & \texttt{Q2\_0} \\
\texttt{L03} & Prelude (1$\times$) & 248.1 & 4.74 & \texttt{IQ1\_S} & \texttt{Q2\_0} & \texttt{IQ1\_S} & \texttt{Q2\_0} \\
\texttt{L04} & Prelude (1$\times$) & 321.1 & 4.31 & \texttt{IQ2\_XXS} & \texttt{Q2\_0} & \texttt{IQ1\_M} & \texttt{Q2\_0} \\
\texttt{L05} & Prelude Exit (1$\times$) & 1140.5 & 2.75 & \texttt{IQ2\_XXS} & \textbf{\texttt{NVFP4}} & \texttt{IQ2\_XXS} & \texttt{Q2\_0} \\
\midrule
\texttt{L06} & Loop Core (3$\times$) & 22.7 & 2.35 & \texttt{IQ2\_XXS} & \texttt{Q2\_0} & \texttt{IQ2\_XXS} & \texttt{Q2\_0} \\
\texttt{L07} & Loop Core (3$\times$) & 56.3 & 3.97 & \texttt{IQ2\_XS} & \texttt{Q2\_0} & \texttt{IQ2\_XXS} & \texttt{Q2\_0} \\
\texttt{L08} & Loop Core (3$\times$) & 88.7 & 3.13 & \texttt{IQ2\_XS} & \texttt{Q2\_0} & \texttt{IQ2\_XXS} & \texttt{Q2\_0} \\
\texttt{L09} & Loop Core (3$\times$) & 96.4 & 5.20 & \texttt{IQ2\_XS} & \texttt{Q2\_0} & \texttt{IQ2\_XXS} & \texttt{Q2\_0} \\
\texttt{L10} & Loop Core (3$\times$) & 105.7 & 4.18 & \texttt{IQ2\_XS} & \texttt{Q2\_0} & \texttt{IQ2\_XXS} & \texttt{Q2\_0} \\
\texttt{L11} & Loop Core (3$\times$) & 155.7 & 6.18 & \texttt{IQ2\_XS} & \textbf{\texttt{NVFP4}} & \texttt{IQ2\_XXS} & \texttt{Q2\_0} \\
\texttt{L12} & Loop Core Mid (3$\times$) & 45.8 & 4.17 & \texttt{IQ2\_XS} & \texttt{Q2\_0} & \texttt{IQ2\_XXS} & \texttt{Q2\_0} \\
\texttt{L13} & Loop Core (3$\times$) & 106.1 & 5.74 & \texttt{IQ2\_XS} & \texttt{Q2\_0} & \texttt{IQ2\_XXS} & \texttt{Q2\_0} \\
\texttt{L14} & Loop Core (3$\times$) & 237.1 & 3.40 & \texttt{IQ2\_XXS} & \texttt{Q2\_0} & \texttt{IQ2\_XXS} & \texttt{Q2\_0} \\
\texttt{L15} & Loop Core (3$\times$) & 341.3 & 11.86 & \texttt{IQ2\_XS} & \textbf{\texttt{NVFP4}} & \texttt{IQ2\_XXS} & \texttt{Q2\_0} \\
\texttt{L16} & Loop Core (3$\times$) & 771.4 & 2.63 & \texttt{IQ2\_XS} & \texttt{Q2\_0} & \textbf{\texttt{IQ2\_XS}} & \texttt{Q2\_0} \\
\texttt{L17} & Loop Core Exit (3$\times$) & \textbf{1805.2} & 6.46 & \texttt{IQ2\_XS} & \textbf{\texttt{NVFP4}} & \texttt{IQ2\_XXS} & \texttt{Q2\_0} \\
\midrule
\texttt{L18} & Coda Entry (1$\times$) & \textbf{1453.9} & \textbf{78.40} & \texttt{IQ2\_XXS} & \textbf{\texttt{NVFP4}} & \texttt{IQ2\_XXS} & \textbf{\texttt{NVFP4}} \\
\texttt{L19} & Coda (1$\times$) & 715.0 & \textbf{32.89} & \texttt{IQ2\_XS} & \texttt{Q2\_0} & \texttt{IQ2\_XXS} & \texttt{Q2\_0} \\
\texttt{L20} & Coda (1$\times$) & 74.1 & 5.47 & \textbf{\texttt{IQ2\_S}} & \texttt{Q2\_0} & \textbf{\texttt{IQ2\_XS}} & \texttt{Q2\_0} \\
\texttt{L21} & Coda (1$\times$) & 53.3 & 3.22 & \texttt{IQ2\_XS} & \texttt{Q2\_0} & \textbf{\texttt{IQ2\_XS}} & \texttt{Q2\_0} \\
\texttt{L22} & Coda (1$\times$) & 86.0 & 7.35 & \textbf{\texttt{IQ2\_S}} & \texttt{Q2\_0} & \textbf{\texttt{IQ2\_XS}} & \texttt{Q2\_0} \\
\texttt{L23} & Coda Readout (1$\times$) & 147.5 & 8.13 & \textbf{\texttt{IQ2\_S}} & \texttt{Q2\_0} & \textbf{\texttt{IQ2\_XS}} & \texttt{Q2\_0} \\
\bottomrule
\end{tabular}
\end{table}

\clearpage
\section{Reproducibility and serving configuration}
\label{app:repro}

\paragraph{Source revisions.} The \href{https://github.com/saim-x/inkling-prune/tree/a448ae4deb76d78f694560fc4a03647a29e16ba2}{experiment repository at \texttt{a448ae4}} contains the scripts and JSON summaries. We use the \href{https://huggingface.co/thinkingmachines/Inkling-2-Mini/tree/c9d028302cd0f035fdf8e7e91f089a4ce94d2195}{upstream model at \texttt{c9d02830}}. The conversion scripts pin \href{https://github.com/ggml-org/llama.cpp/commit/8e23278c7c36f4429fb237467d50e2935a91e655}{\texttt{8e23278c7}}. The local benchmark logs identify \href{https://github.com/ggml-org/llama.cpp/releases/tag/b12818}{\texttt{llama.cpp} b12818} as \texttt{a38695013}. These are distinct revisions.

\paragraph{Checkpoints.} The \href{https://huggingface.co/saimcodes/Inkling-2-Mini-LA-Quant-GGUF/tree/a905a899a8c7e3abc56142d352764a6a20a82cdf}{LA-Quant release} includes the two tuned files, the importance matrix, the projector and the drafter. The general LA-REAP checkpoint is available in \href{https://huggingface.co/saimcodes/Inkling-2-Mini-LA-REAP-64E}{native} and \href{https://huggingface.co/saimcodes/Inkling-2-Mini-LA-REAP-64E-GGUF}{GGUF} formats. For the eight-bit comparison we use \href{https://huggingface.co/ggml-org/Inkling-2-Mini-GGUF/tree/0bdc580634ceac4c4d921f452777bf44228de9af}{\texttt{ggml-org/Inkling-2-Mini-GGUF}} at \texttt{0bdc5806}.

\paragraph{Pipeline.} The empirical allocation script \path{scripts/colab_v200_step_c_cpu.py} takes the saved \path{empirical_kl_profile_v4.json} via \verb|--emp-kl-json|. Omitting this argument selects a different allocation procedure. The function \path{build_empirical_kl_sensitivities} maps the probe results to Eq.~\eqref{eq:allocation}. For both byte budgets the complete assignment is in \path{results/v200/phase25_allocations.json}. The A100 launcher \path{scripts/colab_v200_a100_phase3_only.py} invokes the scale optimization in \path{scripts/colab_v200_phase25_and_3.py}.

\paragraph{Example launch.} The following shell commands serve the smaller all-expert model at a 16K context limit.
\begin{small}
\begin{verbatim}
hf download saimcodes/Inkling-2-Mini-LA-Quant-GGUF \
  Inkling-2-Mini-LA-Quant-2.4bpw.gguf mmproj-F16.gguf \
  dspark-Inkling-2-Mini-Q8_0.gguf --local-dir ./models/la-quant

llama-server -m ./models/la-quant/Inkling-2-Mini-LA-Quant-2.4bpw.gguf \
  --mmproj ./models/la-quant/mmproj-F16.gguf \
  --model-draft ./models/la-quant/dspark-Inkling-2-Mini-Q8_0.gguf \
  --spec-type draft-dspark --spec-draft-n-max 2 -ngld 99 \
  -ngl 99 -np 1 -lm none -fa on -c 16384 \
  --cache-type-k q8_0 --cache-type-v q8_0 --cache-ram 0 --jinja --port 8080
\end{verbatim}
\end{small}

\paragraph{Pruning records.} In \path{results/m4}, use \path{cross_pass_similarity.json}, \path{pruning_manifest.json}, \path{ablations_summary.json} and the disk metrics in \path{capabilities_comparison.json}. The held-out text chunks are the first 24 full blocks after joining nonempty lines of \path{wikitext-2-raw-v1} with two newlines. The scripts \path{colab_m4_run.py} and \path{colab_m4_tier1_v2_and_eval.py} define calibration and tuning. The latter streams FineWeb-Edu, Python and GSM8K training answers, skipping unavailable sources. The saved curve gives update counts, without a final corpus manifest.

\paragraph{Excluded profiles.} The \href{https://huggingface.co/saimcodes/Inkling-2-Mini-LA-REAP-64E-Coder/tree/9357f4551139fef559ff78bdc7f04d9941ff858b}{coding release at \texttt{9357f455}} contains \path{saliency_stats_general_180.npz} and \path{saliency_stats_64e_coder.npz}. Check finiteness of each layer's \path{weighted_norm_sum} array before normalization. Compare \path{results/v110/pruning_manifest.json} with the separate general manifest in \path{results/m4}.

\paragraph{Evaluation inputs.} We use the first 250 ARC-Challenge test examples, 200 HellaSwag validation examples and 200 MMLU-Pro test examples. The KL cache uses teacher replies, synthetic screens (seeds 99000--99011) and 512-token sequences from \path{nvidia/OpenCodeInstruct} after skipping the first 5,000 examples. The scale-tuning corpus builder targets code, math, tool examples, web text and synthetic screenshots. The documented L4 cache-generation path uses NVFP4 experts through \texttt{L19} and an additional \texttt{Q8\_0} conversion of the final four layers for the training teacher. We cannot verify cache identity from the public logs alone.

\paragraph{Recomputing Table~\ref{tab:subset}.} Under \path{results/v200}, join each \path{phase3_tuning_report_*.json} to \path{phase25_ood_kld_report.json} by item identifier. Exclude the indices in \S\ref{sec:reuse}. Within each domain, divide the sum of per-item KL times scored positions by total remaining positions. The full training and teacher caches and all command-line overrides are not included in the pinned repository. The records support recomputation of the reported aggregates but do not suffice for exact replay of training.

\end{document}